%% file: main.tex
\documentclass[conference]{IEEEtran}
\IEEEoverridecommandlockouts

\usepackage[ruled]{algorithm2e}
\usepackage{amsfonts}
\usepackage{amsmath}
\usepackage{amssymb}
\usepackage{amsthm}
\usepackage{balance}
\usepackage{booktabs}
\usepackage{cite}
\usepackage{graphicx}
\usepackage[letterpaper,margin=0.75in,columnsep=0.2in]{geometry}
\usepackage{fancyhdr}
\usepackage{hyperref}
\usepackage{listings}
\usepackage{nicefrac}
\usepackage[percent]{overpic}
\usepackage[caption=false]{subfig}
\usepackage{tabularx}
\usepackage{times}
\usepackage{xcolor}

\AtBeginDocument{%
  \setlength{\textfloatsep}{14pt plus 2pt minus 2pt}%
  \setlength{\floatsep}{12pt plus 2pt minus 2pt}%
  \setlength{\intextsep}{12pt plus 2pt minus 2pt}%
  \setlength{\dbltextfloatsep}{14pt plus 2pt minus 2pt}%
  \setlength{\dblfloatsep}{12pt plus 2pt minus 2pt}%
  \setlength{\abovecaptionskip}{6pt plus 1pt minus 1pt}%
  \setlength{\belowcaptionskip}{0pt}%
}

\makeatletter
\renewcommand{\section}{\@startsection{section}{1}{\z@}%
  {3.0ex plus 1.2ex minus 0.2ex}%
  {1.25ex plus 0.3ex}%
  {\normalfont\normalsize\centering\scshape}}
\renewcommand{\subsection}{\@startsection{subsection}{2}{\z@}%
  {2.0ex plus 0.8ex minus 0.2ex}%
  {0.95ex plus 0.25ex}%
  {\normalfont\normalsize\itshape}}
\makeatother

\newtheorem{theorem}{Theorem}

\newtheorem{proposition}{Proposition}
\newtheorem{assumption}{Assumption}
\newtheorem{definition}{Definition}

\newcommand{\placeholder}[2][\columnwidth]{%
  \fcolorbox{black!55}{gray!12}{%
    \begin{minipage}[c][#2][c]{\dimexpr#1-2\fboxsep-2\fboxrule\relax}%
      \centering\ttfamily\footnotesize [\,PLACEHOLDER\,]\\[2pt]\the#1 wide%
    \end{minipage}}}

\title{\texorpdfstring{\vspace*{0.25in}}{}\Large\bfseries Learning Stunt Driving for Safe Autonomous Agile Maneuvers}

\author{Aliasghar Arab$^{1}$, Mohammad Rahimi Goloujeh$^{2}$, Kiruthiga Shekar$^{3}$, and Jingang Yi$^{4}$%
  \thanks{$^{1}$Agile Safe Autonomous Systems (ASAS) Lab, Tandon School of Engineering, New York University, Brooklyn, NY 11201, USA. \texttt{aliasghar.arab@nyu.edu}}%
  \thanks{$^{2}$University of Florida, Gainesville, FL 32611, USA.}%
  \thanks{$^{3}$General Autonomy, USA. \texttt{kshekar@genauto.ai}}%
  \thanks{$^{4}$Department of Mechanical and Aerospace Engineering, Rutgers University, Piscataway, NJ 08854, USA. \texttt{jgyi@rutgers.edu}}%
}

\begin{document}
  \maketitle
  \thispagestyle{fancy}

  \begin{abstract}
    We present \emph{proLearner}, a safe reinforcement learning framework that
    conducts stunt-level vehicle control the way a professional driver practices:
    from coach instructions, inside a near-optimal safe action band, through
    structured phases. We cast the vehicle control
    problem as a constrained Markov decision process (CMDP) and solve it with a
    maximum-entropy Soft Actor-Critic (SAC) policy. The SAC support is restricted
    by coach instructions, and we chain independently specified phase environments
    with model transfer only, because a single curriculum is brittle at the
    friction limit. The contributions are a CMDP/SAC formulation with
    coach-restricted action support, a professional prior with safety and
    sample-efficiency guarantees under a bounded friction band, and a
    multi-phase curriculum that transfers only the trained model between
    independently specified environments. We evaluate $90^{\circ}$ and
    $180^{\circ}$ parallel drift-parks in CARLA simulations and also on a real
    vehicle. Held-out $90^{\circ}$ parks reach $100\%$ success on $50$ trials at
    nominal friction; clean $180^{\circ}$ parks reach about $83\%$ across a
    friction sweep; and training reaches about $92\%$ success with $0.28$~m /
    $2.2^{\circ}$ mean terminal error in a $5.5$~m slot. Accepted policies are
    certified by a worst-case test over the modeled tire-road friction range.
  \end{abstract}


  \section{Introduction}
  Aggressive vehicle control drives the system dynamics into analytically unstable
  regimes for a finite interval~\cite{arab2021instructed} or holds it at the
  stability limits. Professional stunt drivers do not
  learn these highly precision skills by exploring the full throttle, brake, and steering space.
  They start from coach instructions near a working solution, respect hard
  safety limits because damage is irreversible, and refine within a small
  validated band through structured
  practice~\cite{karinch2000lessons, vande2021decision}.
  This paper studies how an autonomous controller can learn the same class of
  maneuvers safely and efficiently.

\begin{figure}[t]
    \centering
    \includegraphics[trim={0 1.6cm 0 0}, clip, width=\columnwidth]{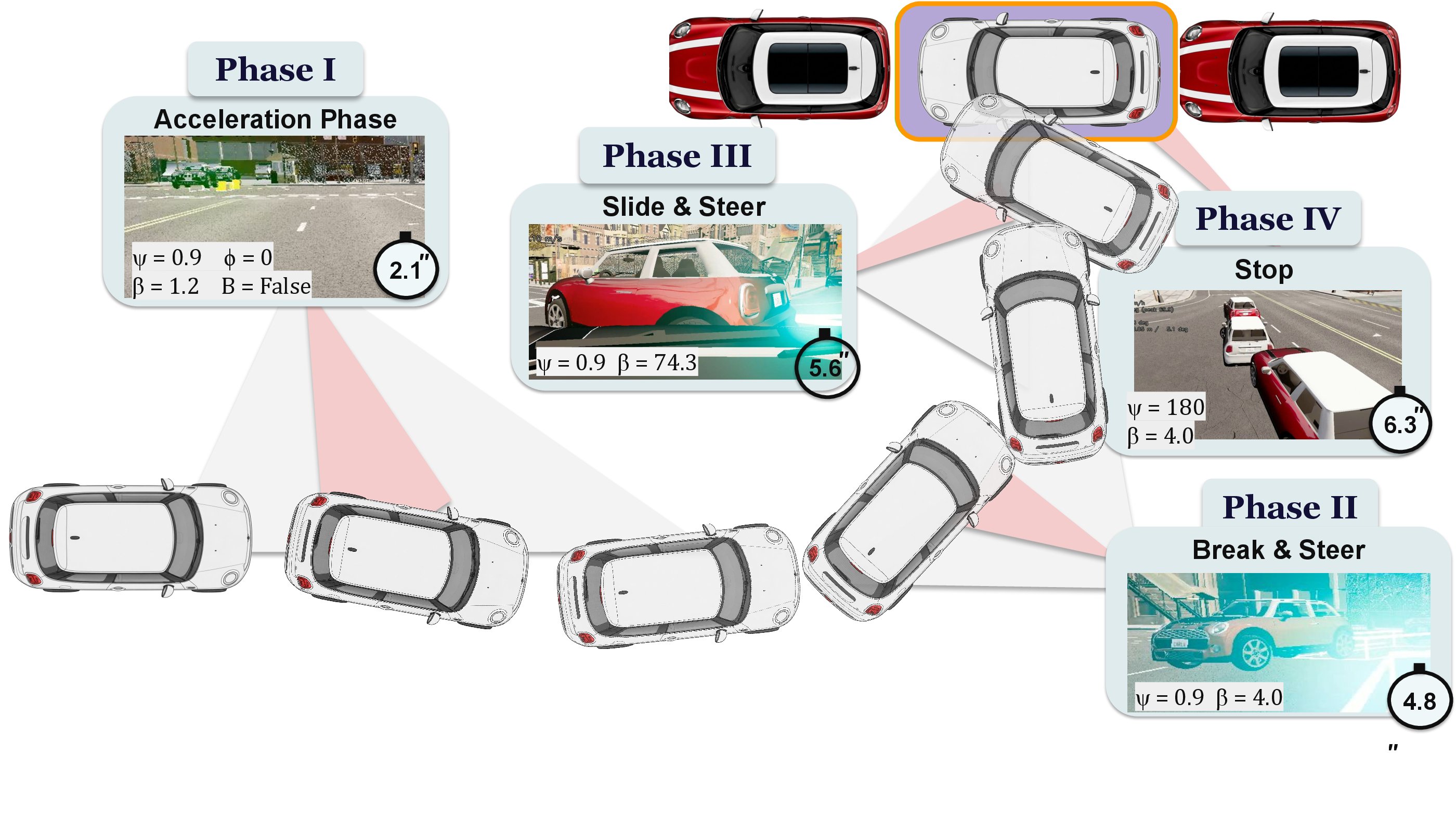}
    \caption{Storyboard of the $180^{\circ}$ parallel drift-park.}
    \label{fig:drift_real}
  \end{figure}

  Representative agile maneuvers are $90^{\circ}$ and $180^{\circ}$ parallel drift-parks
  into a narrow slot (Fig.~\ref{fig:drift_real}), where the vehicle is gracefully driven into a
  tight space through a controlled slide at the stability
  edge~\cite{Arab2024Motion}. Stunt drivers demonstrate this precision in
  practice; Paul Swift set a Guinness World Record for the tightest parallel
  park in an electric car, with $35$~cm to spare~\cite{swift2022tightest}. The
  same capability matters for tight parking, rapid repositioning, and emergency
  maneuvering when a conventional approach cannot fit space or
  time. The vehicle dynamics under agile maneuvers are nonlinear,
  non-affine, and uncertain, and the safety margin is
  narrow~\cite{yi2011stability, baars2021control}.

  Classical controllers and unconstrained deep reinforcement learning (RL)
  control face challenges here: the former need precise models and retuning across vehicles,
  while the latter is unsafe and sample-inefficient at the handling
  limit~\cite{zhao2024adaptive, chen2024deep, cutler2016autonomous}. Prior agentic work used a large language model (LLM)
  actor-critique loop for coach-style maneuver
  guidance~\cite{azdam2025maneuvergpt}. We keep instruction-guided control, but
  encode coach advice as the admissible support of RL policy rather than prompting.

  We formulate the task as a CMDP and solve it with maximum-entropy SAC. Coach
  instructions restrict the stochastic policy to a near-optimal safe action
  band, which improves sample efficiency and avoids irreversible failures. A
  worst-case (WC) test over the bounded tire-road friction range certifies
  accepted policies under modeled uncertainty. Because stunt tasks amplify small
  model or state errors at the friction limit, a single easy-to-hard curriculum
  is brittle; \emph{proLearner} therefore chains independently specified phase
  environments (each with its own objective, constraints, and curriculum) and
  transfers only the trained model between them.

  The contributions are: (i)~a CMDP/SAC formulation with coach-restricted
  action support; (ii)~a professional prior with safety and sample-efficiency
  guarantees for short-time unstable yet safe (SUS) maneuvers under the WC
  band; and (iii)~a general multi-phase curriculum strategy realized for
  parallel drift-parking. We validate $90^{\circ}$ and $180^{\circ}$ parks in
  CARLA and also on a real Vehicle, reporting park accuracy, drift character, friction
  robustness, and learning behavior.

  \label{sec:related}
  Extreme-maneuver control is difficult to generalize with analytical or optimization
  methods that need precise models at the handling
  limit~\cite{yi2011stability, velenis2010steady, baars2021control,
  Arab2024Motion}. Related work on autonomous drifting includes nonlinear MPC
  beyond the stable handling limits~\cite{goh2024beyond, zhou2025adaptive},
  individual-wheel and inertia-drift control~\cite{zhou2025learning}, curriculum or
  deep RL for path drifting and obstacle avoidance~\cite{yu2024curriculum,
  liu2025deep, zhou2025safe}, and computational teaching of driving skills via
  multi-task imitation learning~\cite{gopinath2025computational}; those efforts
  target limit-handling control and instruction, not the stunt-style parallel
  drift-park maneuvers considered here. RL is an alternative for aerial and ground
  vehicles~\cite{cutler2016autonomous, chen2024deep}, but unconstrained exploration is unsafe and
  sample-inefficient for stunt tasks. Safe RL embeds safety in
  learning~\cite{garcia2015} via Lyapunov constraints~\cite{chow2018lyapunov},
  barrier filters~\cite{cheng2019end}, or restricted action
  sets~\cite{dalal2018safe, moldovan2012safe}. We follow the CMDP
  tradition~\cite{altman1999constrained, achiam2017cpo} and make the
  sample-complexity role of the constraint
  explicit~\cite{hasanzadezonuzy2020learning}. We build on maximum-entropy SAC~\cite{haarnoja2018soft}: restricting the stochastic actor support encodes
  the professional prior inside the policy, rather than filtering actions after
  sampling.

  A complementary line of work guides learning with instructions and advice.
  Coach and expert advice reduce exploration effort and improve
  safety~\cite{icarte2018advice, yang2020safe}, and instruction-initialized
  policy search accelerates aggressive
  maneuvers~\cite{arab2021instructed}. Curriculum learning progresses from
  simple to hard~\cite{lin2025survey}, including expert-designed
  schedules and distillation methods such as Mix and
  Match~\cite{czarnecki2018mixmatch}. We keep distillation-style transfer within
  an expert-designed schedule whose bands are compiled from coach instructions by
  a fine-tuned LLM, and we chain independently specified phase environments with
  model transfer only, rather than growing difficulty in one brittle environment
  at the friction limit. Building on WC safety checks for aggressive
  control, the policy
  learns inside those bands under maximum-entropy while certified for WC tests.

  \section{Problem Formulation}
  \label{sec:problem}
\begin{figure}[h!]
    \centering
    \includegraphics[trim={0 0 0 2.2cm}, clip, width=0.95\columnwidth]{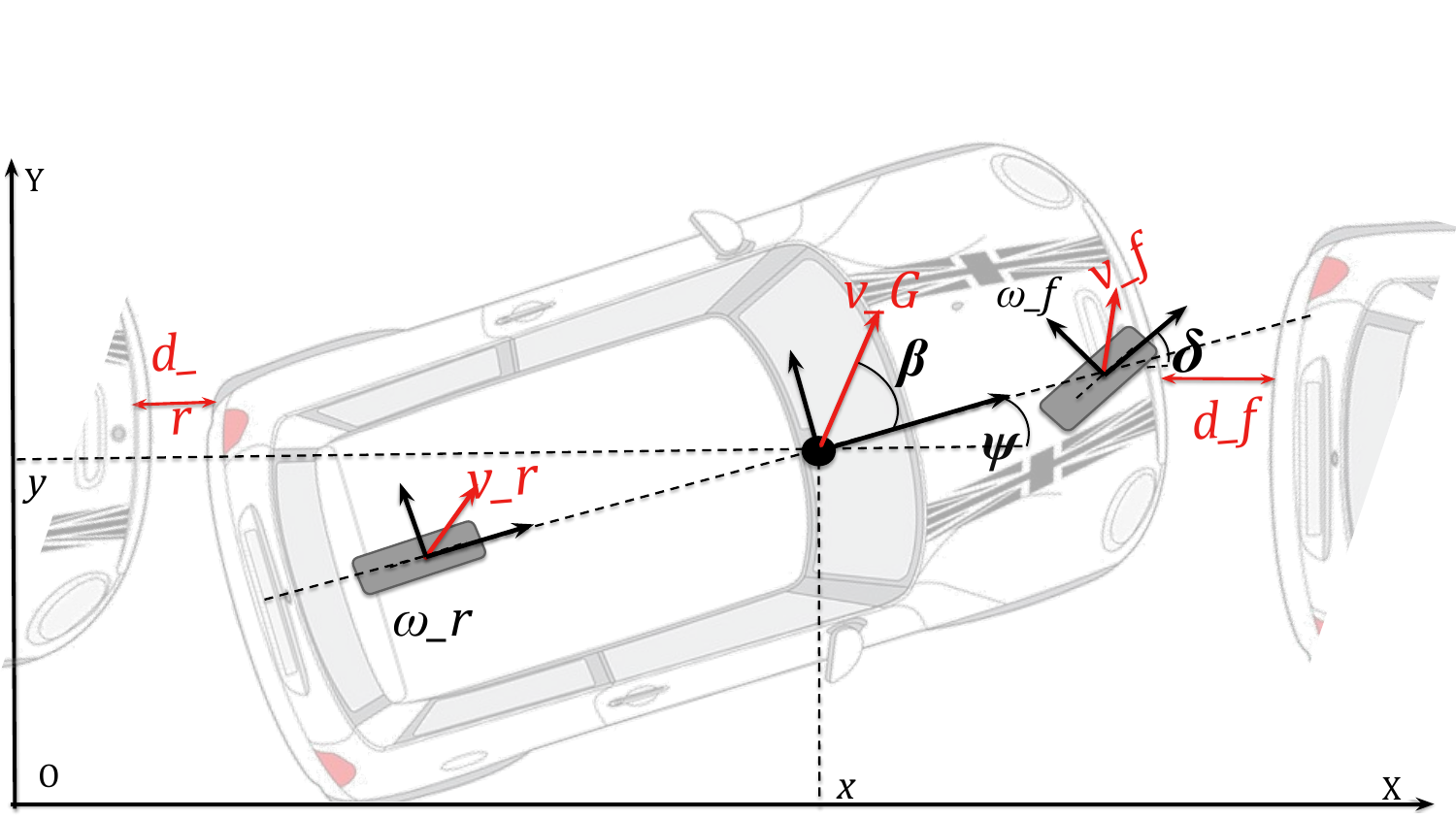}
    \caption{Schematic of the vehicle's plenary motion by a symmetric bicycle. }
    \label{fig:vehicle_schematic}
  \end{figure}

\begin{figure}[h!]
    \centering
    \subfloat[Fixed-speed slice]{%
        \label{fig:phase_a}
      \includegraphics[trim={0 0 0 4cm}, clip, height=1.1in,keepaspectratio]{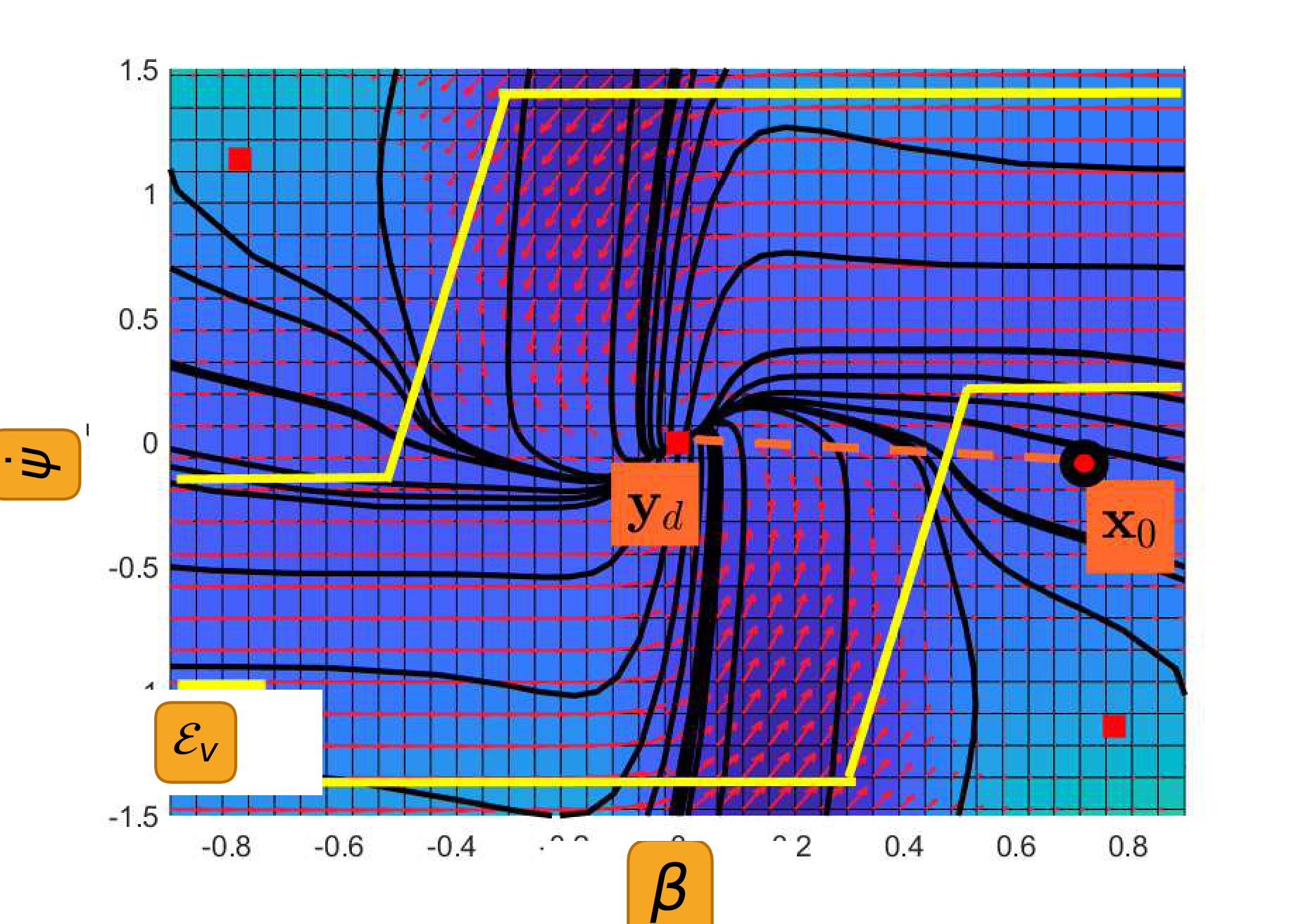}}%
    \hfill
    \subfloat[$90^{\circ}$ drift-park]{%
            \label{fig:phase_b}
      \includegraphics[trim={0 0 0 1.5cm}, clip, height=1.3in,keepaspectratio]{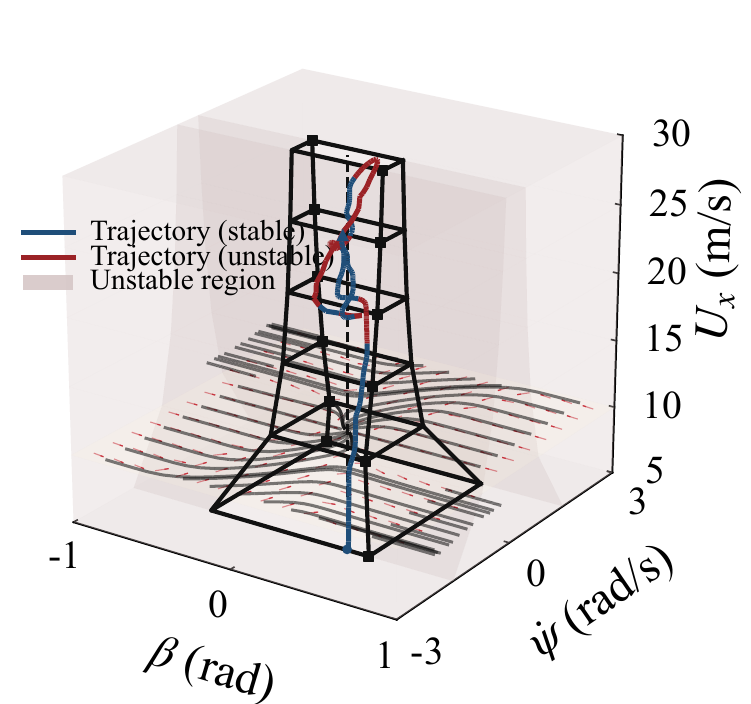}}
    \caption{Stability envelope and SUS $90^{\circ}$ drift-park.
    (a)~Fixed-speed $(\beta,\dot{\psi})$ slice.
    (b)~$90^{\circ}$ trajectory in $(\beta,\dot{\psi},v)$; the $180^{\circ}$ park
    follows the same leave-and-re-enter pattern.}
    \label{fig:phase}
  \end{figure}

  The vehicle dynamic model at the handling limit is a highly nonlinear, constrained, and
  partially unknown. Tire-road friction is uncertain and bounded
  by $\mu\in[\mu_{L},\mu_{H}]$ and estimated with a Gaussian Process
  (GP). The nominal plant uses the mean, and the bounds
  define the uncertainty range for safety assurance. The bicycle model as shown in Fig.~\ref{fig:phase} define the stability envelope, the SUS target for a successful drift-park, and
  the safe set. Let $\boldsymbol{q}=[x\ y\ \psi]^{\top}$ denote location and heading, and
  $\boldsymbol{v}=\dot{\boldsymbol{q}}$ denote velocity in Fig.~\ref{fig:vehicle_schematic}. The policy observes the discrete state
  $\boldsymbol{z}_{t}=\bigl[\boldsymbol{q}_{t}^{\top}\ \boldsymbol{v}_{t}^{\top}\ \boldsymbol{w}_{t}^{\top}\bigr]^{\top}$,
  where $\boldsymbol{w}_{t}$ collects relative environment features (clearances
  and relative velocities to parked cars, and related quantities). The control input is
  $\boldsymbol{u}=[\delta\ \theta\ b_{\mathrm{f}}\ b]^{\top}$, with steering
  $\delta$, throttle actuation $\theta$, and brake actuator $b_{\mathrm{f}}$.

  Observation and action of the SAC policy, are written
for safety analysis as
  \begin{equation}
    \boldsymbol{z}_{t+1} = \boldsymbol{f}_{n}(\boldsymbol{z}_{t},
    \boldsymbol{u}_{t}) + \boldsymbol{f}_{u}(\boldsymbol{z}_{t},
    \boldsymbol{u}_{t}),
    \label{eq:model}
  \end{equation}
\noindent with nominal map $\boldsymbol{f}_{n}$ and uncertainty $\boldsymbol{f}_{u}$
  induced by $\mu\in[\mu_{L},\mu_{H}]$. The lateral behavior that governs drifting is described by the single-track
  (bicycle) model of classical vehicle-stability
  analysis~\cite{vehicle,yi2011stability,Arab2024Motion}. Treating the
  longitudinal speed $v$ as a slowly varying parameter and applying small-angle
  approximations, the side-slip angle $\beta$ and yaw rate $\dot{\psi}$ as
  \begin{equation}
    \dot{\beta}=\frac{F_{yf}+F_{yr}}{m\,v}-\dot{\psi},\qquad
    \ddot{\psi}=\frac{L_{f}F_{yf}-L_{r}F_{yr}}{I_{z}},
    \label{eq:bicycle}
  \end{equation}
  where $F_{yf}$ and $F_{yr}$ are the front and rear lateral tire forces, $m$ is
  the vehicle mass, $I_{z}$ is the yaw moment of inertia about the mass center,
  and $L_{f}$, $L_{r}$ are the distances from the mass center to the front and
  rear axles. The lateral forces saturate at the friction limit through the
  friction-circle bound $\sqrt{F_{x}^{2}+F_{y}^{2}}\le\mu F_{z}$, with tire
  normal load $F_{z}$, so the attainable $(\beta,\dot{\psi})$ motion is set by
  $\mu\in[\mu_{L},\mu_{H}]$. Dynamics model in~\eqref{eq:bicycle} underlies the phase
  portraits in Fig.~\ref{fig:phase}(a) shows the fixed-speed envelope that
  delimits the lateral part of $\mathcal{S}$, with a stable equilibrium at the
  origin coexisting with two unstable saddles, and  Fig.~\ref{fig:phase}(b) shows SUS target the
  learned policies must reproduce, plotted in $(\beta,\dot{\psi},v)$ with
  longitudinal speed $U_{x}$ for the $90^{\circ}$ drift park maneuver.
\vspace{-5mm}
  
  \begin{definition}[Stability envelope~\cite{yi2011stability,Arab2024Motion}]
    \label{def:envelope}
    For a fixed speed $v$ and friction range $[\mu_{L},\mu_{H}]$, the stability
    envelope $\mathcal{E}_{v}\subset\mathbb{R}^{2}$ is the set of side-slip and
    yaw-rate pairs $(\beta,\dot{\psi})$ from which the open-loop
    dynamics~\eqref{eq:bicycle} can be driven back to the stable equilibrium by an admissible steering and drive command.
  \end{definition}

  \begin{definition}[Irreversible failure set]
    \label{def:failure}
    A subset $\mathcal{F}\subset\mathcal{Z}$ is an irreversible failure set if it
    is closed under the dynamics, i.e. $\boldsymbol{z}_{t}\in\mathcal{F}$ implies
    $\boldsymbol{z}_{t+1}\in\mathcal{F}$ for every admissible $\boldsymbol{u}_{t}$
    and every realization of $\boldsymbol{f}_{u}$ within its bounds. States in
    $\mathcal{F}$ model collision or damages which no
    control action can recover.
  \end{definition}

  The envelope is delimited by a yaw-rate limit $|\dot{\psi}|\le\mu g/v$ and a
  rear-tire side-slip limit $|\beta|\le\beta_{\max}$, the parallelogram-like
  region bounded by the outer curves as shown  in Fig.~\ref{fig:phase}(a). Stacking the
  slices over speed yields the three-dimensional envelope
  $\mathcal{E}=\{(\beta,\dot{\psi},v):(\beta,\dot{\psi})\in\mathcal{E}_{v}\}$,
  the pyramid that narrows as $v$ increases as shown in Fig.~\ref{fig:phase}(b). We partition the discrete state space of $\boldsymbol{z}_t$
  into a safe set $\mathcal{S}\subset\mathcal{Z}$ and its
  complement. The lateral
  projection of $\mathcal{S}$ contains the envelope $\mathcal{E}_{v}$ of
  Definition~\ref{def:envelope} and a recoverable transient set outside it. A
  professional stunt maneuver deliberately leaves $\mathcal{E}_{v}$ for a
  bounded interval and must re-enter it before reaching any irreversible
  failure set $\mathcal{F}$.

  A maneuver of duration $T$ under policy $\pi$ from
  $\boldsymbol{z}_{0}\in\mathcal{S}$ is SUS when there exists a nonempty interval
  $I\subset[0,T]$ such that, for all $\mu\in[\mu_{L},\mu_{H}]$,
  (i)~$(\beta_{t},\dot{\psi}_{t})\notin\mathcal{E}_{v_{t}}$ for all $t\in I$;
  (ii)~$\boldsymbol{z}_{t}\in\mathcal{S}$, equivalently
  $\boldsymbol{z}_{t}\notin\mathcal{F}$, for all $t\in[0,T]$; and
  (iii)~a recovery time $t_{r}\in(I,T]$ returns
  $(\beta_{t_{r}},\dot{\psi}_{t_{r}})$ to $\mathcal{E}_{v_{t_{r}}}$.
  Condition~(i) is the instability that produces the slide; (ii) and~(iii)
  keep it safe. The $90^{\circ}$ trajectory in
  Fig.~\ref{fig:phase}(b) is of this form: blue segments lie in
  $\mathcal{E}$, red segments leave it, and both eventually re-enter the pyramid.
  The $180^{\circ}$ drift-park maneuvers have the same pattern.


  A sufficient condition on the sojourn outside the envelope is elementary: let
  $\tau_{\mathrm{rec}}(\boldsymbol{z})$ be the infimum time in which an
  admissible control returns the lateral state of $\boldsymbol{z}$ to
  $\mathcal{E}_{v}$, and let $\tau_{\mathcal{F}}(\boldsymbol{z})$ be the infimum
  time in which any admissible control reaches $\mathcal{F}$. If
  $\tau_{\mathrm{rec}}(\boldsymbol{z})<\tau_{\mathcal{F}}(\boldsymbol{z})$ at every
  state encountered outside $\mathcal{E}_{v}$, then any closed-loop trajectory
  whose sojourn outside $\mathcal{E}_{v}$ does not exceed $\tau_{\mathrm{rec}}$ at
  the exit state satisfies (i)--(iii) and never enters $\mathcal{F}$: a brief
  open-loop-unstable sojourn is SUS only when recovery is strictly faster than
  escape to $\mathcal{F}$. Coach bands $\mathcal{A}_{\mathrm{pro}}$ are designed
  so that actions stay in that recoverable region of Fig.~\ref{fig:phase};
  Section~\ref{sec:method} then learns a policy inside those bands rather than
  discovering the pattern by unrestricted exploration.

  \begin{definition}[Safe maneuver under uncertainty]
    \label{def:safe}
    A maneuver executed by policy $\pi$ from $\boldsymbol{z}_{0}\in\mathcal{S}$ is
    safe if, for all $t\in[0,T]$ and
    $\mu\in[\mu_{L},\mu_{H}]$, the closed-loop state satisfies
    $\boldsymbol{z}_{t}\in\mathcal{S}$, equivalently
    $\boldsymbol{z}_{t}\notin\mathcal{F}$ and the geometric and actuator limits
    hold. In particular every SUS maneuver is safe, including those that leave
    $\mathcal{E}_{v}$ for a bounded interval.
  \end{definition}

  Given the interface~$(\boldsymbol{z},\boldsymbol{u})$, the
  uncertain plant~\eqref{eq:model}, a target pose $\boldsymbol{q}^{\ast}$
  (a $90^{\circ}$ or $180^{\circ}$ parallel park), friction bounds
  $[\mu_{L},\mu_{H}]$, and a safe set $\mathcal{S}$ consistent with
  Fig.~\ref{fig:phase}, the goal of this work is to learn a (stochastic) policy
  $\pi(\boldsymbol{u}\mid\boldsymbol{z})$ that
  (i)~completes the park to $\boldsymbol{q}^{\ast}$ with high success rate and
  small terminal pose error;
  (ii)~remains safe in the sense of Definition~\ref{def:safe}, and
  (iii)~realizes an SUS excursion, i.e.,
  a controlled leave and re-entry of $\mathcal{E}_{v}$ without entering
  $\mathcal{F}$.
  Exploration must respect irreversibility: policies that leave a
  recoverable band of actions are inadmissible during learning and execution.


  \section{ProLearner: Learn Like a Pro}
  \label{sec:method}
\begin{figure}[t]
    \centering
    \newcommand{\fbnt}[1]{\colorbox{white}{\scriptsize$#1$}}%
    \begin{overpic}[trim={0 4.2cm 0 0}, clip, width=0.5\textwidth]{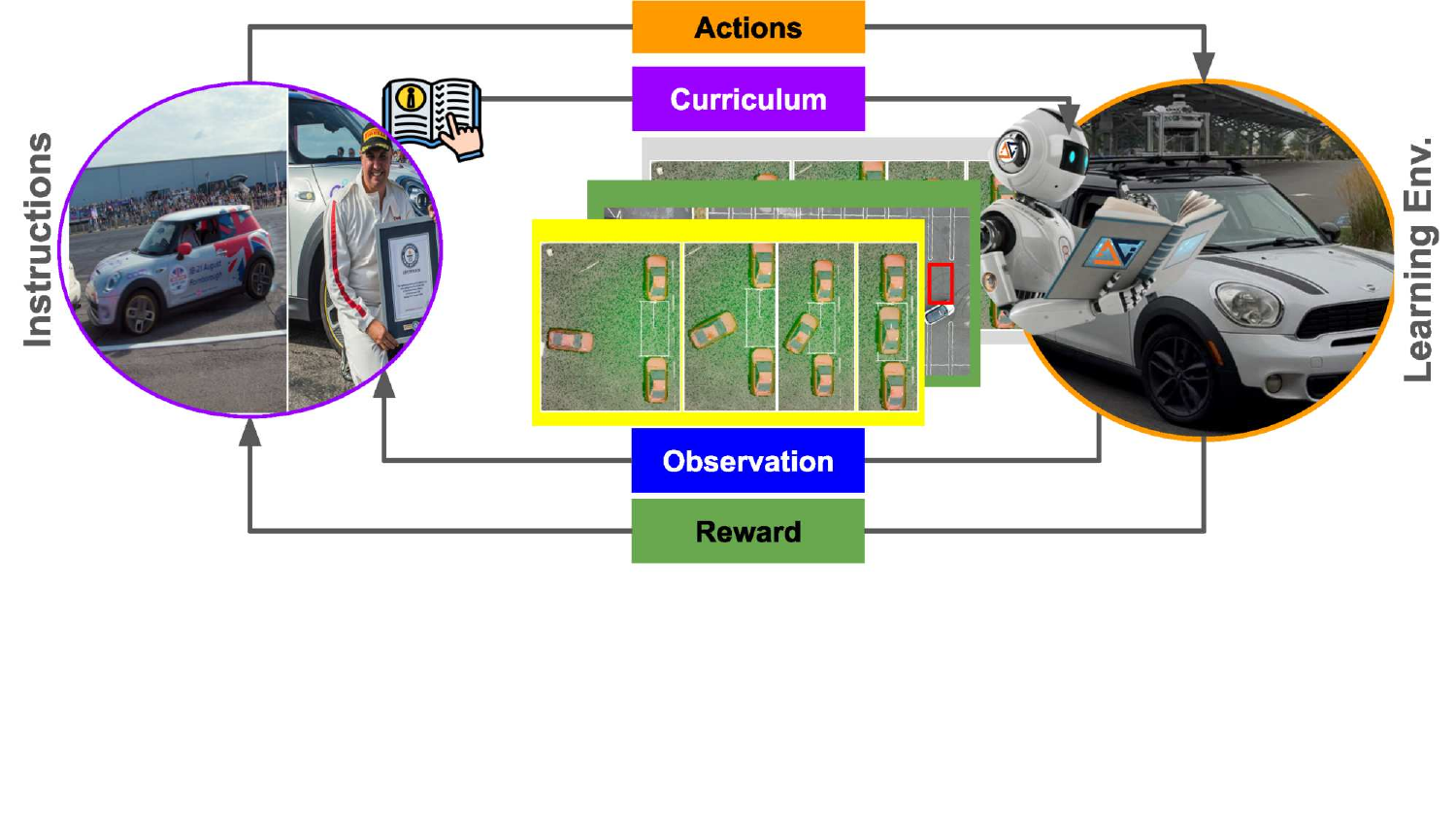}
      \put(59.0,37.5){\fbnt{\boldsymbol{a}_t\in\mathcal{A}^{(k)}_{\mathrm{pro}}}}
      \put(61.0,32.5){\fbnt{\{\mathcal{A}^{(k)}_{\mathrm{pro}}\}_{k=1}^{M}}}
      \put(39.0,25.5){\fbnt{\pi^{(1)}}}
      \put(37.0,16.0){\fbnt{\pi^{(i)}}}
      \put(30.0,8.0){\fbnt{\boldsymbol{z}_t\in\mathcal{Z}}}
      \put(30.0,2.0){\colorbox{white}{\scriptsize$r_t$~\eqref{eq:reward}}}
      \put(7.0,32.0){\colorbox{white}{\scriptsize instr.$\,\mapsto\mathcal{A}^{(k)}_{\mathrm{pro}}$}}
      \put(75.0,10.0){\colorbox{white}{\scriptsize $\pi^{(k)}\!\in\!\Pi^{(k)}_{\mathrm{pro}}$}}
    \end{overpic}
    \caption{The \emph{proLearner} loop on a simulated $180^{\circ}$ drift-park:
    LLM compiler (left), curriculum and stage policies (center), SAC (right).}
    \label{fig:framework}
  \end{figure}

\emph{proLearner}, shown in Fig.~\ref{fig:framework}, solves
this learning objective as a closed coach-led loop. On the left, coach instructions are compiled by an
LLM into the curriculum of near-optimal safe bands
$\{\mathcal{A}^{(k)}_{\mathrm{pro}}\}_{k=1}^{M}$. On the right, a maximum-entropy
SAC policy practices in the learning environment, exchanging actions
$\boldsymbol{a}_{t}\in\mathcal{A}^{(k)}_{\mathrm{pro}}$, observations
$\boldsymbol{z}_{t}$, and reward $r_{t}$. The center panel is the maneuver under
the active band, with stage policies $\pi^{(1)}$ to $\pi^{(4)}=\pi_{\mathrm{exec}}$
and the knowledge-transfer term $\mathcal{L}^{(k)}_{\mathrm{kt}}$ marking how
competence advances. A WC tire-road test certifies each stage before acceptance;
across phases, only the model transfers
(Section~\ref{subsec:multiphase}). We develop the single-phase problem first,
then the outer composition.

  \subsection{Stunt Maneuvering as a CMDP}
  We model stunt maneuvering as a CMDP
  $\mathcal{T}=\{\mathcal{Z},\mathcal{A},P,r,c,\gamma,\mathcal{S}\}$, where
  $\mathcal{Z}$ is the discrete state set of $\boldsymbol{z}$,
  $\mathcal{A}$ the action set, identified with the
  discrete-time control $\boldsymbol{u}$,
  $P(\boldsymbol{z}_{t+1}\mid\boldsymbol{z}_{t},\boldsymbol{a}_{t})$ the
  transition kernel induced by~\eqref{eq:model} under friction uncertainty,
  $r:\mathcal{Z}\times\mathcal{A}\to\mathbb{R}$ the reward, $c:\mathcal{Z}\times
  \mathcal{A}\to\mathbb{R}_{\ge 0}$ an immediate safety cost, $\gamma\in(0,1)$ the
  discount, and $\mathcal{S}$ the safe set of Definition~\ref{def:safe}. A policy
  $\pi(\boldsymbol{a}\mid\boldsymbol{z})$ maps states to distributions over
  actions, with value and action-value functions
  \begin{equation}
    \begin{aligned}
      V^{\pi}(\boldsymbol{z}) &= \mathbb{E}^{\pi}\!\Big[\textstyle\sum_{t=0}^{\infty}
      \gamma^{t} r(\boldsymbol{z}_{t},\boldsymbol{a}_{t}) \,\Big|\, \boldsymbol{z}_{0}
      = \boldsymbol{z}\Big],&\\
      Q^{\pi}(\boldsymbol{z},\boldsymbol{a}) &= \mathbb{E}^{\pi}\!\big[r + \gamma
      V^{\pi}(\boldsymbol{z}')\big].
    \end{aligned}
    \label{eq:value}
  \end{equation}
  The constrained objective maximizes expected return subject to a bound $d$ on
  the discounted safety cost,
  \begin{equation}
    \max_{\pi}\ V^{\pi}(\boldsymbol{z}_{0})
    \quad\text{s.t.}\quad
    \mathbb{E}^{\pi}\!\Big[\textstyle\sum_{t=0}^{\infty}\gamma^{t}
    c(\boldsymbol{z}_{t},\boldsymbol{a}_{t})\Big] \le d .
    \label{eq:cmdp}
  \end{equation}
  This CMDP is the formal content of the observation--action--reward exchange on
  the right of Fig.~\ref{fig:framework}.

We solve~\eqref{eq:cmdp} with a maximum-entropy SAC
  policy~\cite{haarnoja2018soft}. Maximum-entropy RL augments the return with the
  policy entropy $\mathcal{H}$, which yields the objective
  \begin{equation}
    J(\pi) = \mathbb{E}^{\pi}\!\Big[\textstyle\sum_{t=0}^{\infty}\gamma^{t}\big(
    r(\boldsymbol{z}_{t},\boldsymbol{a}_{t}) + \alpha\,\mathcal{H}(\pi(\cdot\mid
    \boldsymbol{z}_{t}))\big)\Big],
    \label{eq:maxent}
  \end{equation}
  where the parameter $\alpha$ balances reward and exploration. The soft
  action-value satisfies the fixed point
  \begin{equation}
    \begin{aligned}
      Q(\boldsymbol{z}_{t},\boldsymbol{a}_{t}) &= r_{t} + \gamma\,
      \mathbb{E}_{\boldsymbol{z}_{t+1}}\!\big[V(\boldsymbol{z}_{t+1})\big],\\
      V(\boldsymbol{z}) &= \mathbb{E}_{\boldsymbol{a}\sim\pi}\!\big[Q(\boldsymbol{z},
      \boldsymbol{a}) - \alpha\log\pi(\boldsymbol{a}\mid\boldsymbol{z})\big],
    \end{aligned}
    \label{eq:softq}
  \end{equation}
  and the actor is updated by minimizing the expected Kullback-Leibler (KL)
  divergence to the exponentiated soft value,
  \begin{equation}
    \pi_{\mathrm{new}} = \arg\min_{\pi'}\ \mathbb{E}_{\boldsymbol{z}}\!\Big[
    \mathrm{KL}\!\Big(\pi'(\cdot\mid\boldsymbol{z})\ \Big\|\
    \tfrac{\exp(\tfrac{1}{\alpha}Q(\boldsymbol{z},\cdot))}{\mathcal{N}_{Q}
    (\boldsymbol{z})}\Big)\Big].
    \label{eq:actor}
  \end{equation}
  The safety constraint in~\eqref{eq:cmdp} is enforced with a Lagrange
  multiplier $\lambda\ge 0$ that augments the reward with $-\lambda\,
  c(\boldsymbol{z},\boldsymbol{a})$ and is updated by dual
  ascent~\cite{achiam2017cpo}. The actor is a squashed Gaussian, so that
  $\boldsymbol{a} = \tanh(\boldsymbol{\mu}_{\theta}(\boldsymbol{z}) +
  \boldsymbol{\sigma}_{\theta}(\boldsymbol{z})\odot\boldsymbol{\epsilon})$ with
  $\boldsymbol{\epsilon}\sim\mathcal{N}(0,I)$, which gives a stochastic policy
  with bounded support, the property we exploit next.

  \begin{algorithm}[h!]
    \caption{ProLearner: Stunt Instructions}
    \label{alg:pro}
    \DontPrintSemicolon
    \SetAlgoNoEnd
    \SetAlgoVlined
    \SetAlgoSkip{}
    \SetAlgoInsideSkip{}
    \SetAlCapSkip{0pt}
    \SetInd{0.25em}{0.5em}
    \setlength{\algomargin}{0.2em}
    \setlength{\interspacetitleruled}{0pt}
    \setlength{\parskip}{0pt}
    \SetAlFnt{\small\linespread{0.82}\selectfont}
    \SetAlCapFnt{\small}
    \SetAlCapNameFnt{\small}
    \SetKwInOut{Input}{Input}
    \SetKwInOut{Output}{Output}
    \Input{Phases $\{\mathcal{E}_{p}\}_{p=1}^{\Phi}$; $\mathcal{T}_{p}$, $[\mu_{L},\mu_{H}]$, $r_{p}$~\eqref{eq:reward}, $d_{p}$}
    \Output{Certified policy $\pi_{\mathrm{exec}}$}
    Initialize seed $\pi_{1}^{(0)}$ from instruction\;
    \For{$p=1$ \KwTo $\Phi$}{
      Compile $\mathcal{C}_{p}=\{\mathcal{A}^{(k)}_{\mathrm{pro},p}\}_{k=1}^{M_{p}}$ from LLM instructions\;
      \For{$k=1$ \KwTo $M_{p}$}{
        Warm-start $\pi_{p}^{(k)}\in\Pi^{(k)}_{\mathrm{pro},p}$ from $\pi_{p}^{(k-1)}$\;
        \While{stage $k$ is not WC-certified}{
          Sample $\boldsymbol{a}\sim\pi_{p}^{(k)}(\cdot\mid\boldsymbol{z})$ truncated to $\mathcal{A}^{(k)}_{\mathrm{pro},p}$\;
          Update critic~\eqref{eq:softq}, actor~\eqref{eq:actor} with~\eqref{eq:kt}; $\lambda$ by dual ascent on~\eqref{eq:cmdp}\;
          Certify Assumption~\ref{as:safeband} by WC test~\eqref{eq:wc}\;
          \lIf{WC test fails}{tighten $\mathcal{A}^{(k)}_{\mathrm{pro},p}$}
        }
      }
      $\pi_{p}^{\star}\leftarrow\pi_{p}^{(M_{p})}$; $\pi_{p+1}^{(0)}\leftarrow\pi_{p}^{\star}$\tcp*{\eqref{eq:phasetransfer}}\;
    }
\Return $\pi_{\mathrm{exec}}\leftarrow\pi_{\Phi}^{\star}$\;
  \end{algorithm}
  
  \subsection{The Professional Prior}
  A professional driver searches only a coach-validated band of actions. For each
  state $\boldsymbol{z}$, that band is a compact set
  $\mathcal{A}_{\mathrm{pro}}(\boldsymbol{z})\subseteq\mathcal{A}$ with diameter
  $D_{\mathrm{pro}}=\sup_{\boldsymbol{z}}\operatorname{diam}
  \mathcal{A}_{\mathrm{pro}}(\boldsymbol{z})$. For the drift-park,
  $\mathcal{A}_{\mathrm{pro}}$ constrains steering and handbrake on per-phase
  intervals across approach, slide, and settling.

  A professional curriculum is an ordered sequence of $M$ near-optimal safe bands
  $\mathcal{A}^{(1)}_{\mathrm{pro}},\dots,\mathcal{A}^{(M)}_{\mathrm{pro}}$ of
  rising complexity (approach speed and slot tightness for the drift-park),
  compiled from coach instructions by a fine-tuned LLM, with policy classes
  $\Pi^{(k)}_{\mathrm{pro}}$ and diameters $D^{(k)}_{\mathrm{pro}}$. Stage $k$
  trains $\pi^{(k)}\in\Pi^{(k)}_{\mathrm{pro}}$, warm-started from the certified
  stage-$(k-1)$ policy; the executed policy is $\pi_{\mathrm{exec}}=\pi^{(M)}$,
  labeled $\pi^{(1)},\dots,\pi^{(4)}$ in Fig.~\ref{fig:framework} from novice to
  professional.

  We grow difficulty with a naive task-based schedule~\cite{weng2020curriculum} on approach speed $\bar{v}$ and slot clearance $g$, with
  grids $\bar{v}_{1}<\dots<\bar{v}_{n_{v}}$ and $g_{1}>\dots>g_{n_{g}}$. The
  schedule sweeps speed at the loosest slot, then tightens the slot and resets
  speed,
  \begin{equation}
    \begin{aligned}
      \boldsymbol{d}_{k}&=\big(\bar{v}_{i(k)},\,g_{j(k)}\big),\\
      i(k)&=\big((k-1)\bmod n_{v}\big)+1,\quad
      j(k)=\big\lceil k/n_{v}\big\rceil,
    \end{aligned}
    \label{eq:naive}
  \end{equation}
  for $k=1,\dots,M$ with $M=n_{v}n_{g}$. The seed $\boldsymbol{d}_{1}=
  (\bar{v}_{1},g_{1})$ is the easiest sub-maneuver and the terminal stage
  $\boldsymbol{d}_{M}=(\bar{v}_{n_{v}},g_{n_{g}})$ is the full target maneuver.
  Each configuration $\boldsymbol{d}_{k}$ fixes the target location
  $\boldsymbol{q}^{\ast}_{k}$ and, through the LLM compiler, the coach band
  $\mathcal{A}^{(k)}_{\mathrm{pro}}$. Consecutive stages reuse competence through the distillation-style
  knowledge-transfer term $\mathcal{L}^{(k)}_{\mathrm{kt}}$ marked in
  Fig.~\ref{fig:framework}, following Mix and
  Match~\cite{czarnecki2018mixmatch},
  \begin{equation}
    \mathcal{L}^{(k)}_{\mathrm{kt}} = \mathbb{E}_{\boldsymbol{z}}\!\big[
    \mathrm{KL}\big(\pi^{(k-1)}(\cdot\mid\boldsymbol{z})\,\big\|\,
    \pi^{(k)}(\cdot\mid\boldsymbol{z})\big)\big],
    \label{eq:kt}
  \end{equation}
  and stage $k$ maximizes~\eqref{eq:maxent} in $\mathcal{A}^{(k)}_{\mathrm{pro}}$ with
  an annealed penalty $-\lambda_{\mathrm{kt}}\mathcal{L}^{(k)}_{\mathrm{kt}}$.
  Relative to a difficulty-only schedule~\cite{weng2020curriculum}, each level
  also restricts exploration to a WC-safe band, and the schedule is compiled from
  coach instructions.

  We parameterize the actor so that its support lies in
  $\mathcal{A}_{\mathrm{pro}}$: the squashed-Gaussian mean is mapped into
  $\mathcal{A}_{\mathrm{pro}}(\boldsymbol{z})$ and the samples are truncated to
  that set. Let $\Pi_{\mathrm{pro}}$ denote the resulting class of policies. Two
  assumptions make the prior useful rather than merely restrictive.

  \begin{assumption}[Near-optimal instruction]
    \label{as:nearopt}
    There exists $\pi_{\mathrm{pro}}^{\ast}\in\Pi_{\mathrm{pro}}$ with
    $V^{\ast}-V^{\pi_{\mathrm{pro}}^{\ast}}\le\varepsilon_{\mathrm{pro}}$, where
    $V^{\ast}$ is the optimal value over the unrestricted action space. The
    instruction band contains a near-optimal solution.
  \end{assumption}

  \begin{assumption}[Worst-case safe band]
    \label{as:safeband}
    For every $\boldsymbol{z}\in\mathcal{S}$ and every
    $\boldsymbol{a}\in\mathcal{A}_{\mathrm{pro}}(\boldsymbol{z})$, the one-step
    reachable set under~\eqref{eq:model} stays in $\mathcal{S}$ for all friction
    realizations $\mu\in[\mu_{L},\mu_{H}]$.
  \end{assumption}

  Assumption~\ref{as:safeband} is what the certification stage verifies; we treat
  it as given here and establish the two properties that motivate the framework.

  \begin{proposition}[]
    \label{prop:safety}
    Under Assumption~\ref{as:safeband}, any policy $\pi\in\Pi_{\mathrm{pro}}$
    started from $\boldsymbol{z}_{0}\in\mathcal{S}$ keeps
    $\boldsymbol{z}_{t}\in\mathcal{S}$ for all $t\ge 0$ and all
    $\mu\in[\mu_{L},\mu_{H}]$. Consequently the vehicle never enters the
    irreversible failure set $\mathcal{F}$, during either learning or execution.
  \end{proposition}

  \begin{proof}
    By induction. The base case holds since $\boldsymbol{z}_{0}\in\mathcal{S}$.
    Assume $\boldsymbol{z}_{t}\in\mathcal{S}$. Any action sampled by
    $\pi\in\Pi_{\mathrm{pro}}$ lies in
    $\mathcal{A}_{\mathrm{pro}}(\boldsymbol{z}_{t})$, so by
    Assumption~\ref{as:safeband} the next state
    $\boldsymbol{z}_{t+1}\in\mathcal{S}$ for every admissible friction
    realization. Since $\mathcal{S}\cap\mathcal{F}=\varnothing$, the trajectory
    never reaches $\mathcal{F}$.
  \end{proof}

  Thus Algorithm~\ref{alg:pro} must truncate every sample to
  $\mathcal{A}^{(k)}_{\mathrm{pro}}$, promote a stage only after the WC
  test~\eqref{eq:wc} verifies Assumption~\ref{as:safeband}, and tighten the
  band if that test fails. If the trajectory leaves $\mathcal{E}_{v}$, the
  excursion remains SUS when the sojourn is shorter than the recovery time
  $\tau_{\mathrm{rec}}$.

  \begin{theorem}[Sample efficiency of the professional prior]
    \label{thm:sample}
    Suppose the value function $V^{\pi}$ in Eq.~\eqref{eq:value} is $\ell_{V}$-Lipschitz in the policy parameters
    over $\Pi_{\mathrm{pro}}$ and that each learning update improves the value by
    at least $\eta>0$ while the policy is $\varepsilon$-suboptimal. If the policy
    is initialized at the coach instruction $\pi_{0}\in\Pi_{\mathrm{pro}}$, then
    the number of updates to reach an $\varepsilon$-optimal policy satisfies
    \begin{equation}
      K \le \frac{V^{\ast}-V^{\pi_{0}}}{\eta}
      \le \frac{\varepsilon_{\mathrm{pro}} + \ell_{V} D_{\mathrm{pro}}}{\eta}.
      \label{eq:Kbound}
    \end{equation}
    Moreover, the exploration required to cover the action space scales with the
    covering number $N(\mathcal{A}_{\mathrm{pro}},\rho)$, which is monotone in the
    band diameter $D_{\mathrm{pro}}$ ans a constant parameter.
  \end{theorem}

  \begin{proof}
    Under Assumption~\ref{as:nearopt} and Lipschitz continuity, the initial gap
    is $V^{\ast}-V^{\pi_{0}}\le\varepsilon_{\mathrm{pro}}+\ell_{V}D_{\mathrm{pro}}$.
    Each update reduces the gap by at least $\eta$ while the policy is
    $\varepsilon$-suboptimal, and the gap is bounded below by zero, so a
    monotonicity argument gives the bound on $K$ in~\eqref{eq:Kbound}. The
    covering-number statement follows because the sample complexity of
    $\varepsilon$-covering a compact action set is controlled by
    $N(\mathcal{A}_{\mathrm{pro}},\rho)$, which does not increase when the set
    shrinks~\cite{hasanzadezonuzy2020learning}.
  \end{proof}

  Algorithm~\ref{alg:pro} realizes~\eqref{eq:Kbound} by coach (or
  predecessor) initialization, narrow per-stage bands
  $\mathcal{A}^{(k)}_{\mathrm{pro}}$, and~\eqref{eq:kt}; a larger band slows
  learning and multiplies irreversible interactions.

  \subsection{Multi-Phase Curriculum Strategy}
\label{subsec:multiphase}
Inside each environment, performances are guaranteed by packing rotation, slot entry, and robustness into one curriculum couples uncertainty sources at the
friction limit, so \emph{proLearner} instead solves an ordered set of
$\Phi$ phases
  $\mathcal{E}_{1},\dots,\mathcal{E}_{\Phi}$. Each phase $\mathcal{E}_{p}$ is a
  self-contained learning environment defined by its own CMDP
  $\mathcal{T}_{p}=\{\mathcal{Z}_{p},\mathcal{A}_{p},P_{p},r_{p},c_{p},\gamma,
  \mathcal{S}_{p}\}$, with a phase objective, a phase safe set $\mathcal{S}_{p}$
  and cost bound $d_{p}$, and its own professional curriculum
  $\mathcal{C}_{p}=\{\mathcal{A}^{(k)}_{\mathrm{pro},p}\}_{k=1}^{M_{p}}$. Phase $p$ returns a certified policy
  $\pi_{p}^{\star}$, obtained by solving $\mathcal{T}_{p}$ over $\mathcal{C}_{p}$
  with the single-phase procedure. The phases are coupled only through model
  transfer: certified policy then initializes the next,
  \begin{equation}
    \pi_{p}^{(0)}=\pi_{p-1}^{\star},\qquad p=2,\dots,\Phi,
    \label{eq:phasetransfer}
  \end{equation}
  while the environment $\mathcal{T}_{p}$, its hyperparameters, and its curriculum
  $\mathcal{C}_{p}$ are set independently for each phase. The executed policy is
  $\pi_{\mathrm{exec}}=\pi_{\Phi}^{\star}$.
  
  The reward encodes the objectives a coach would emphasize: make progress
  toward the target location $\boldsymbol{q}^{\ast}$, track the expected heading,
  hold target speed, produce
  the intended slide, and stop precisely. With per-term weights $\rho_{\bullet}$ and
  a small time penalty $c_{\tau}$,
  \begin{equation}
    r_{t} = \rho_{p}\,r^{\mathrm{prog}}_{t} + \rho_{h}\,r^{\mathrm{head}}_{t}
    + \rho_{s}\,r^{\mathrm{speed}}_{t} + \rho_{d}\,r^{\mathrm{drift}}_{t}
    + \rho_{e}\,r^{\mathrm{stop}}_{t} - c_{\tau}.
    \label{eq:reward}
  \end{equation}
  The safety cost $c(\boldsymbol{z},\boldsymbol{a})$ penalizes proximity to the
  geometric limits of the maneuver area and side-slip beyond a recoverable
  threshold. Certification uses the WC clearance test
  \begin{equation}
    \min_{\mu\in[\mu_{L},\mu_{H}]}\ \big(\text{clearance to }\partial\mathcal{S}\big)
    \ \ge\ 0,\qquad t\in[0,T],
    \label{eq:wc}
  \end{equation}
  which is the operational form of Assumption~\ref{as:safeband} in
  Algorithm~\ref{alg:pro}; that procedure an executable counterpart of the
  loop in Fig.~\ref{fig:framework}.

  \section{Experiments}
  \label{sec:experiments}
\subsection{Evaluaiton Setup}
  \label{sec:setup}
  \label{sec:results}
\begin{figure}[ht!]
    \centering
    \includegraphics[height=2.3in,keepaspectratio]{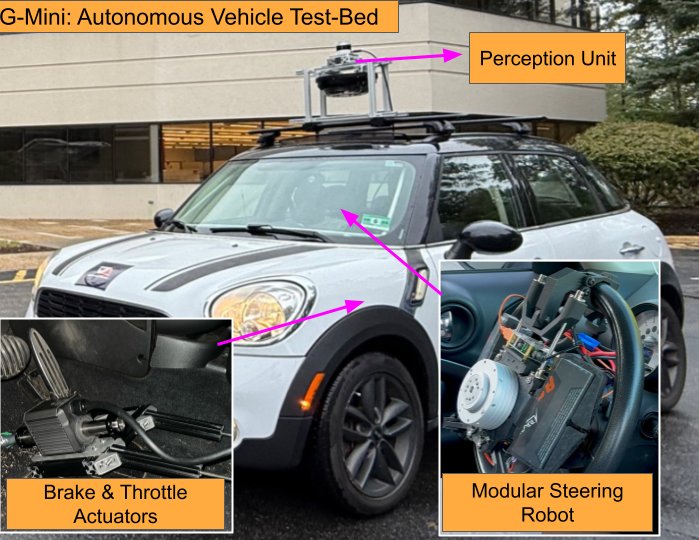}
    \caption{G-Mini autonomous vehicle test-bed: roof-mounted perception unit,
    brake and throttle actuators, and modular steering robot.}
    \label{fig:gmini}
  \end{figure}

  We evaluate \emph{ProLearner} in CARLA simulations, an open high-fidelity urban driving
  simulator with tunable vehicle and tire-road parameters, and also on an
  autonomous vehicle test-bed shown in Fig.~\ref{fig:gmini}. The testing vehicle was a Mini Cooper S instrumented
  with a roof-mounted perception unit, brake and throttle actuators, and a
  modular steering robot.

\begin{figure}[hb!]
    \centering
    \subfloat[$90^{\circ}$ parallel drift-park]{%
      \includegraphics[width=0.49\textwidth]{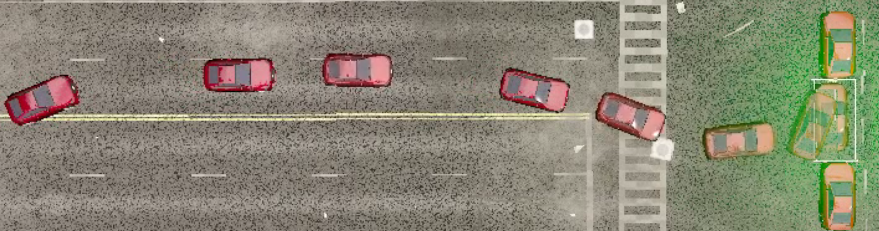}%
      \label{fig:carla_90}}%
    \hfill
    \subfloat[$180^{\circ}$ parallel drift-park]{%
      \includegraphics[width=0.49\textwidth]{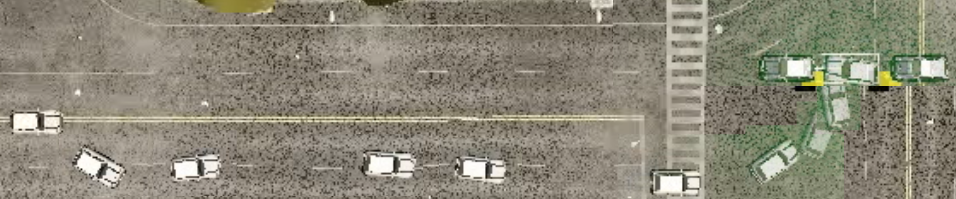}%
      \label{fig:carla_180}}
    \caption{Bird-eye view of $90^{\circ}$ and
    $180^{\circ}$ drift-parks in CARLA simulation.}
    \label{fig:carla}
  \end{figure}
  
  Training uses SAC under~\eqref{eq:maxent},
  an actor truncated to $\mathcal{A}_{\mathrm{pro}}$, and the Lagrangian
  constraint of~\eqref{eq:cmdp}. Observations follow $\boldsymbol{z}$;
  actions are steering, throttle, service brake, and a gated
  handbrake at $50$~Hz ($\gamma=0.997$, $\tau=0.002$). Levels clear after a
  fifty-episode window at $\ge 80\%$ success; mass is randomized by about
  $\pm4\%$. Phase $\mathcal{E}_{5}$ refines CARLA physical parameters (including
  the friction model) from real vehicle telemetry before returning to simulation.
  Evaluation metrics include are terminal pose error, peak side-slip, success rate, and sample
  efficiency; we report absolute performance because no published controller
  matches this protocol. Table~\ref{tab:phases} lists the $\Phi=5$ phases; only the model
  transfers~\eqref{eq:phasetransfer}. The $90^{\circ}$ and $180^{\circ}$ parks
  differ only in coach instruction and $\boldsymbol{q}^{\ast}$; an LLM compiles
  both into the bands and phase curricula of that table.

  \begin{table}[t]
    \centering
    \caption{Five-phase \emph{proLearner} schedule for the parallel drift-park.}
    \label{tab:phases}
    \renewcommand{\arraystretch}{1.0}
    \setlength{\tabcolsep}{4pt}
    \footnotesize
    \begin{tabularx}{\columnwidth}{@{}c X X@{}}
      \toprule
      Phase & Environment objective & Curriculum variable \\
      \midrule
      $\mathcal{E}_{1}$ & Drift and rotate to $90^{\circ}/180^{\circ}$, no slot
        constraint & Approach distance, short to long \\
      $\mathcal{E}_{2}$ & Drift-park into a slot between cars at target heading &
        Slot clearance $g$, loose to tight \\
      $\mathcal{E}_{3}$ & Refine at the tightest slot to raise success rate &
        Clearance $g$ and speed $\bar{v}$ at terminal levels \\
      $\mathcal{E}_{4}$ & Robustness and singularity test of the fixed policy &
        Random seeds and perturbed initial conditions \\
      $\mathcal{E}_{5}$ & Simulation-to-reality-to-simulation validation &
        Identified model parameters \\
      \bottomrule
    \end{tabularx}
  \end{table}

 \begin{figure*}[ht!]
    \centering
    \subfloat[Overhead capture]{%
      \includegraphics[width=0.49\textwidth]{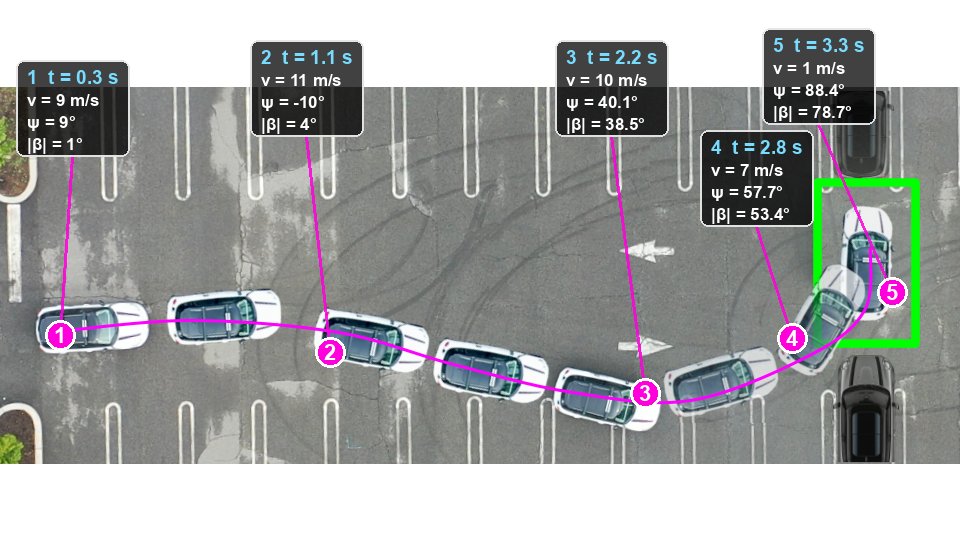}%
      \label{fig:realworld_topdown}}%
    \hfill
    \subfloat[Measured telemetry]{%
      \includegraphics[width=0.47\textwidth]{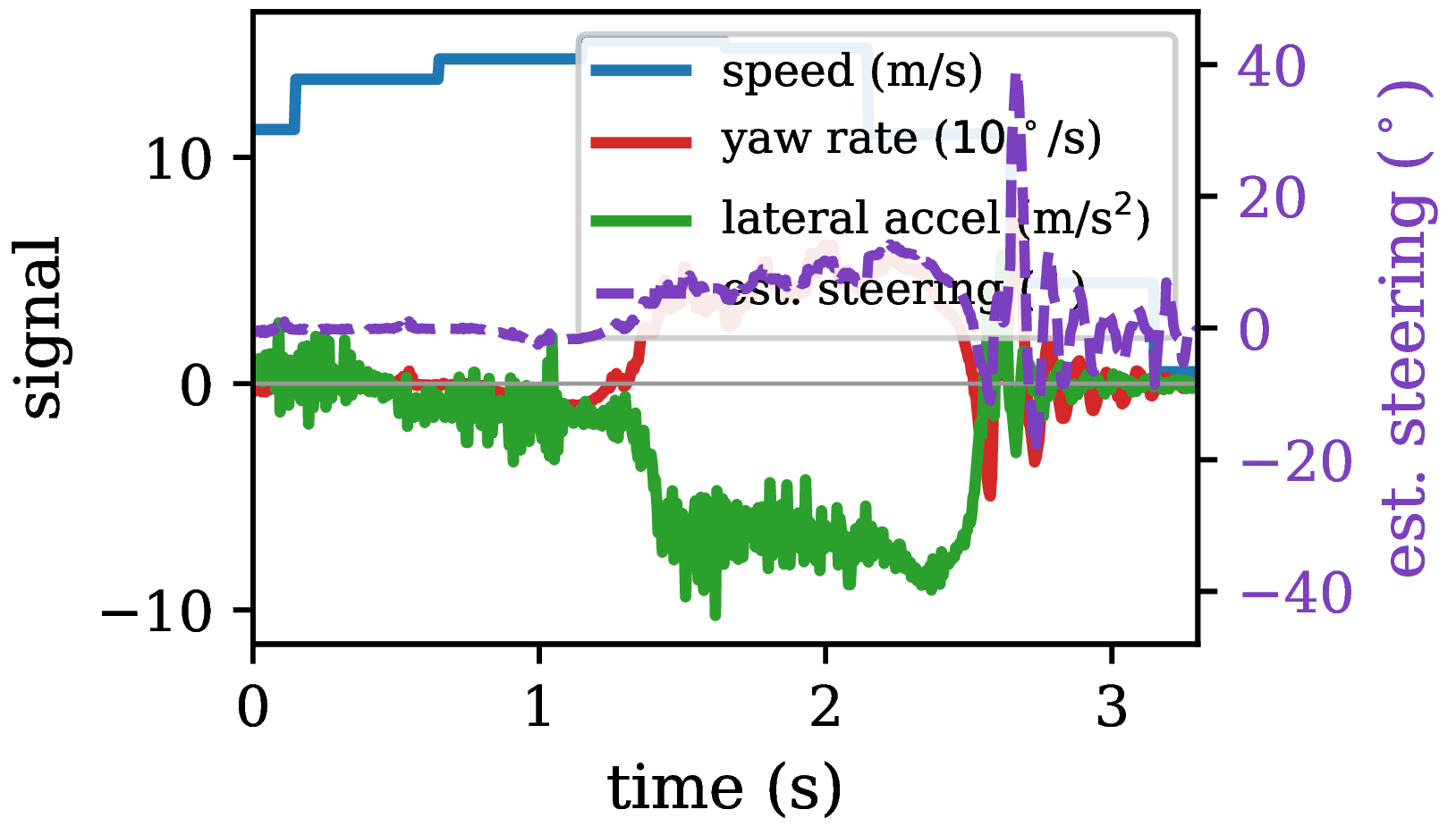}%
      \label{fig:exp_signals}}
    \caption{Real-world $90^{\circ}$ drift-park. (a)~Overhead capture with pose
    callouts. (b)~Speed, yaw rate (scaled $\tfrac{1}{10}$), lateral acceleration,
    and a kinematic-bicycle steering estimate over $3.3$\,s (playback at
    $2\times$).}
    \label{fig:model_realworld}
  \end{figure*}
  
\begin{figure}[h!]
    \centering
    \includegraphics[width=\columnwidth]{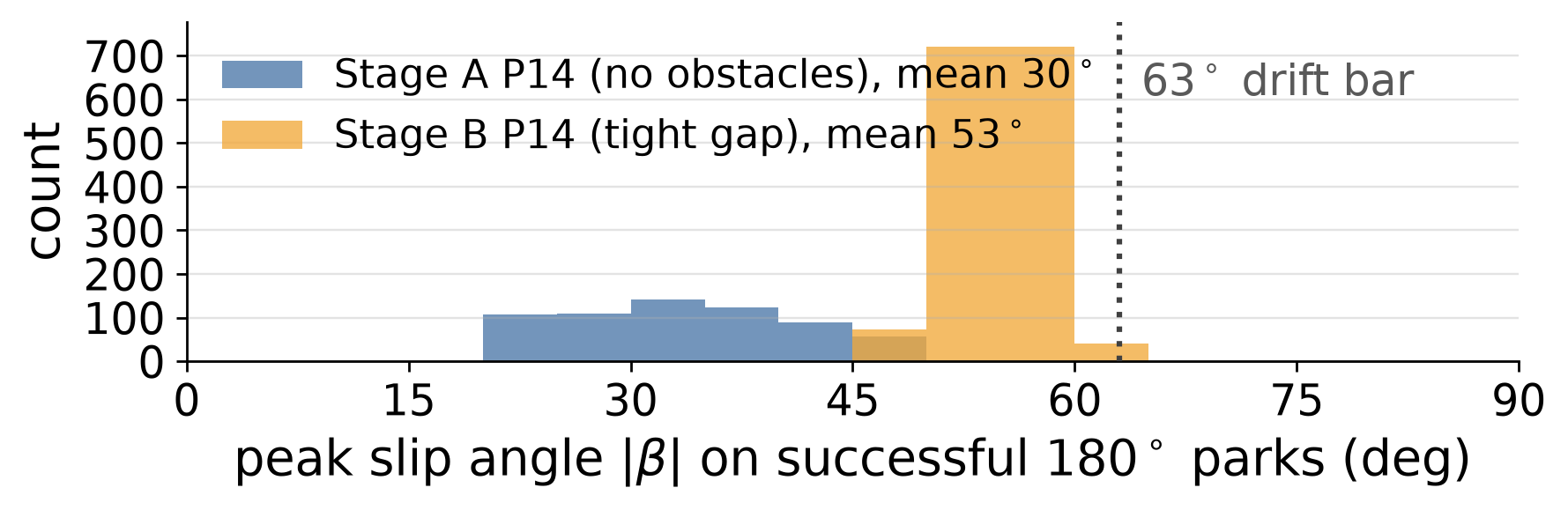}
    \caption{Peak side-slip on successful $180^{\circ}$ parks in free space
    ($\mathcal{E}_{1}$) versus the tight slot ($\mathcal{E}_{3}$).}
    \label{fig:slipcompare}
\end{figure}
  \subsection{Maneuver performance}
\begin{figure*}[h!]
    \centering
    \includegraphics[trim={0 .4 0 2.2cm}, clip, width=\textwidth]{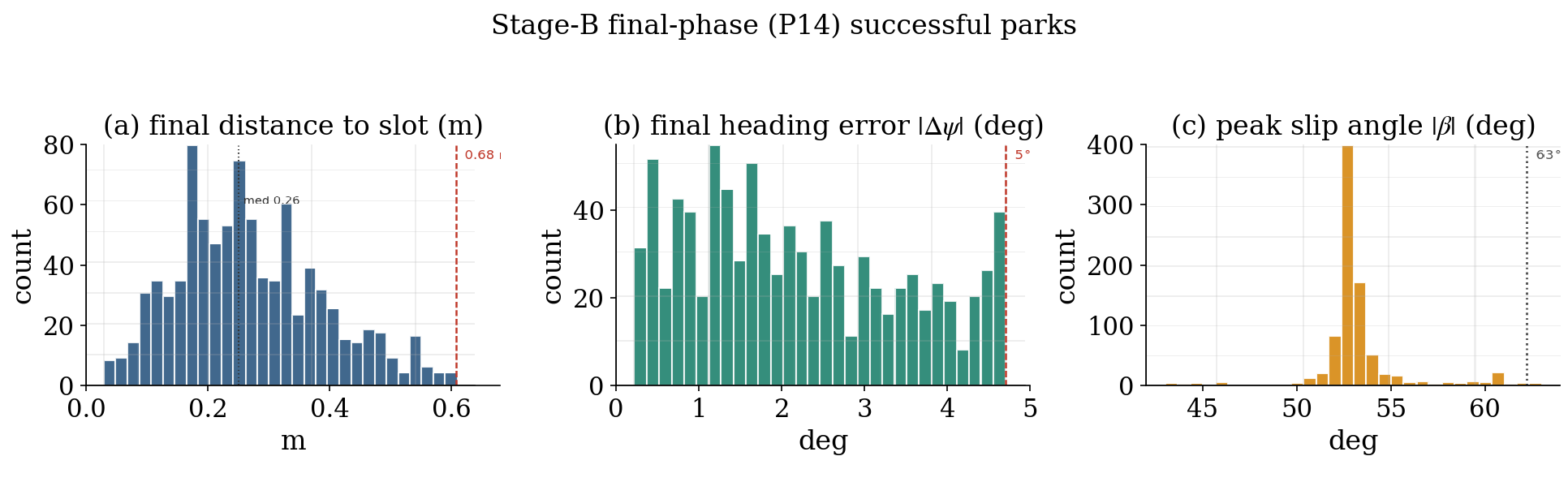}
    \caption{Final-policy residuals on successful terminal-phase $180^{\circ}$
    parks between cars. (a)~Distance to the slot. (b)~Heading error. (c)~Peak
    side-slip.}
    \label{fig:profiles}
  \end{figure*}

  Figs.~\ref{fig:carla}(a) and~\ref{fig:carla}(b) show successful CARLA
  executions of the $90^{\circ}$ and $180^{\circ}$ parks as top-down strobe
  composites. In both panels the vehicle enters from the left:
  (a)~slides into the highlighted slot; (b)~a $16$--$22$\,s window of the
  $180^{\circ}$ park covers approach, rotation through the slide, and rest
  reversed in the target slot. For $180^{\circ}$ drift parking maneuver,
  Table~\ref{tab:maneuvers} summarizes the gain from free space
  ($\mathcal{E}_{1}$) to the tight slot ($\mathcal{E}_{3}$; $5.5$~m gap, car
  length $3.81$~m): success rises from
  about $68\%$ to about $92\%$, with mean terminal distance $0.28$~m and heading
  error $2.2^{\circ}$. Peak side-slip on successful parks rises to about
  $53^{\circ}$ (Fig.~\ref{fig:slipcompare}), a more committed slide in the
  constrained slot but below the $63^{\circ}$ committed-drift threshold.
  Fig.~\ref{fig:profiles} reports the corresponding residual distributions:
  final distance (median $0.26$~m, success gate $0.68$~m), heading error
  ($5^{\circ}$ gate), and peak side-slip clustering near $53^{\circ}$.

    \begin{table}[hb!]
    \centering
    \caption{End-of-phase performance of the $180^{\circ}$ drift-park at the
    terminal free-space and tight-slot levels.}
    \label{tab:maneuvers}
    \small
    \begin{tabular}{@{}lcc@{}}
      \toprule
      Metric & Free space ($\mathcal{E}_{1}$) & Between cars ($\mathcal{E}_{3}$) \\
      \midrule
      Success rate (\%)                 & $68$ ($99$ last-$100$) & $92$ ($100$ last-$300$) \\
      Final position error (m)          & $0.47$ & $0.28$ \\
      Final heading error ($^{\circ}$)  & $3.6$  & $2.2$ \\
      Peak side-slip ($^{\circ}$)       & $30$   & $53$ \\
      \bottomrule
    \end{tabular}
  \end{table}

  Table~\ref{tab:friction} lists held-out success under tire-friction variation
  ($30$ episodes per $\mu$ on the $180^{\circ}$ clean sweep, $100$ noisy-$\mu$
  trials, and for $90^{\circ}$ $50$ episodes at $\mu=0.95$ and $1.00$ and $25$ at
  $\mu=1.05$):
  the mid-band $\mu\in[0.98,1.02]$ stays at or above $97\%$ for $180^{\circ}$,
  with edges and noisy-$\mu$ trials lower, and $90^{\circ}$ peaks at $100\%$ at
  nominal $\mu$. Successful parks remain near $0.1$~m and $1$--$2^{\circ}$
  terminal error. Guarantees hold for $\mu\in[\mu_{L},\mu_{H}]$; outside that
  range the band must be re-certified.

  \begin{table}[b!]
    \centering
    \caption{Held-out park statistics under tire-friction variation.}
    \label{tab:friction}
    \footnotesize
    \renewcommand{\arraystretch}{0.95}
    \setlength{\tabcolsep}{3.5pt}
    \begin{tabular}{@{}llccc@{}}
      \toprule
      Maneuver & Condition & Success (\%) & Dist (m) & $|\mathrm{yaw}|$ ($^{\circ}$) \\
      \midrule
      $180^{\circ}$ & $\mu=0.96$ & $50$ & $0.14$ & $1.3$ \\
      $180^{\circ}$ & $\mu=0.97$ & $63$ & $0.14$ & $1.3$ \\
      $180^{\circ}$ & $\mu=0.98$ & $97$ & $0.13$ & $1.4$ \\
      $180^{\circ}$ & $\mu=0.99$ & $97$ & $0.11$ & $1.6$ \\
      $180^{\circ}$ & $\mu=1.00$ & $100$ & $0.12$ & $1.3$ \\
      $180^{\circ}$ & $\mu=1.01$ & $97$ & $0.12$ & $1.3$ \\
      $180^{\circ}$ & $\mu=1.02$ & $100$ & $0.09$ & $1.4$ \\
      $180^{\circ}$ & $\mu=1.03$ & $83$ & $0.09$ & $1.0$ \\
      $180^{\circ}$ & $\mu=1.04$ & $60$ & $0.08$ & $1.0$ \\
      $180^{\circ}$ & noisy $\mu$ & $81$ & $0.11$ & $1.2$ \\
      \midrule
      $90^{\circ}$ & $\mu=0.95$ & $78$ & $0.11$ & $1.5$ \\
      $90^{\circ}$ & $\mu=1.00$ & $100$ & $0.09$ & $1.2$ \\
      $90^{\circ}$ & $\mu=1.05$ & $68$ & $0.09$ & $2.2$ \\
      \bottomrule
    \end{tabular}
  \end{table}

\begin{figure}[t!]
    \centering
    \subfloat[Learning curve]{%
      \includegraphics[width=0.49\textwidth]{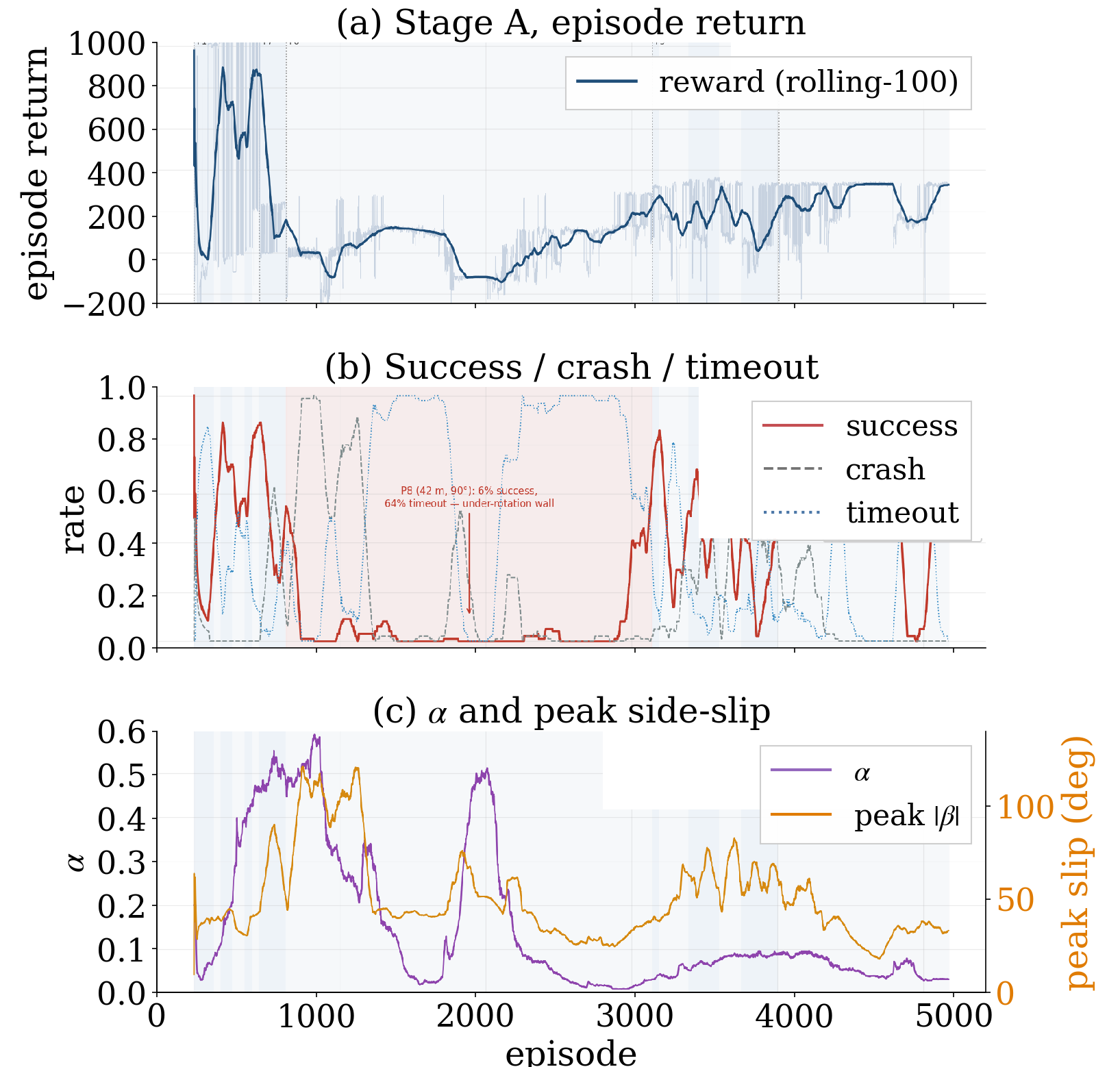}%
      \label{fig:learning}}%
    \hfill
    \subfloat[Reward terms]{%
      \includegraphics[width=0.49\textwidth]{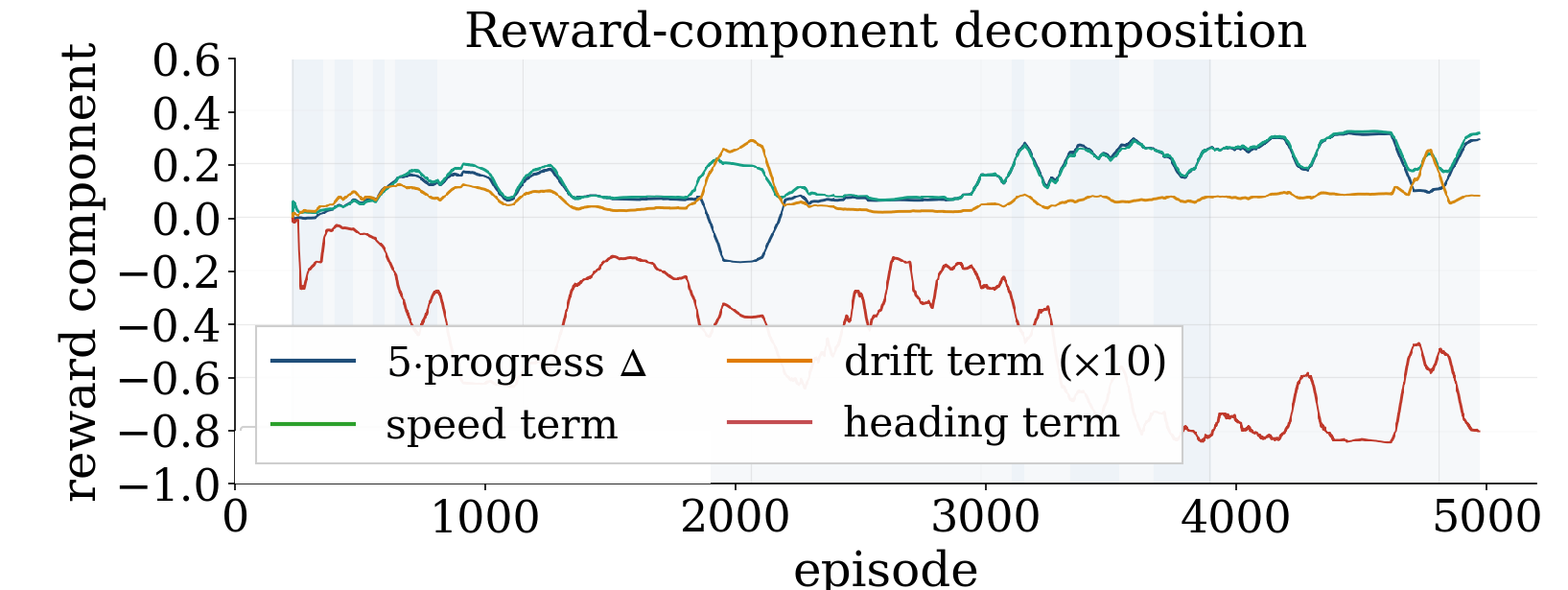}%
      \label{fig:rewardterms}}
    \caption{Free-space phase $\mathcal{E}_{1}$ of the $180^{\circ}$ drift-park.
    (a)~Episode return, success/crash/timeout, and $\alpha$ with peak side-slip.
    (b)~Reward-component decomposition ($100$-episode rolling means; drift term
    scaled by $10$).}
    \label{fig:learns}
  \end{figure}

  For actual experiments, Fig.~\ref{fig:model_realworld} shows a $90^{\circ}$
  drift-park approaching at up to about $15$~m/s, with peak lateral acceleration
  near $10$~m/s$^{2}$ and peak yaw rate about $83^{\circ}$/s.
  Fig~\ref{fig:learns} (a) overlays successive poses (magenta) on an overhead capture into the
  target slot (green), with numbered callouts of time, speed $v$, heading
  $\psi$, and side-slip magnitude $|\beta|$, scaled to the $3.81$~m vehicle
  length. Fig~\ref{fig:learns} (b) plots measured speed, yaw rate, and lateral acceleration
  over the first $3.3$\,s, together with a steering estimate from a kinematic
  bicycle model.
  
  Fig.~\ref{fig:learning} shows free-space $\mathcal{E}_{1}$ learning for
  $180^{\circ}$ over fourteen curriculum levels as alternating bands (from
  scratch, Mini Cooper~S, $0.02$~s control tick; $100$-episode rolling means).
  Early levels clear quickly; a near-quarter-turn wall then stalls for about
  $2500$ episodes near $6\%$ success before the remaining levels recover to
  about $99\%$ over the last $100$ episodes of the terminal level. Stacked
  panels are episode return; success, crash, and timeout rates with that wall
  shaded; and the entropy factor $\alpha$ rising and collapsing through the
  wall, with rolling peak side-slip. Fig.~\ref{fig:rewardterms} shows the
  matching collapse and recovery of progress, speed, and heading terms as the
  rotation levels are mastered. Seeded fine-tuning of the full stack peaks near
  $89\%$ ($90^{\circ}$) and $95\%$ ($180^{\circ}$) across three seeds.
  Restricting the actor to $\mathcal{A}_{\mathrm{pro}}$ is required for a usable
  park; unconstrained SAC at the handling limit does not. The LLM is used only
  as an instruction into bands and phases.
  
  \subsection{Discussion}
  \label{sec:discussion}
  Existing extreme-maneuver controllers rely on precise limit-handling models,
  including nonlinear MPC and related optimization schemes, or on unconstrained
  RL that explores freely at the friction limit. Those approaches are effective
  for path tracking and sustained drift when the plant is well identified, but
  they do not target the stunt-style parallel parks studied here, where the
  vehicle must enter and leave the unstable region under tight clearance
  constraints; we therefore report absolute performance rather than a
  head-to-head baseline under an unmatched protocol. Relative to model-based
  controllers, \emph{proLearner} replaces online trajectory optimization with a
  CMDP/SAC policy whose support is restricted to WC-safe professional bands
  compiled from coach instructions and chains phases by model transfer instead
  of solving one monolithic constrained optimization problem; relative to
  unrestricted deep RL, that band restriction makes learning usable, as
  unconstrained SAC does not produce a reliable park at the handling limit in
  our setting.

  Guaranteed safety holds only inside the certified friction band
  $[\mu_{L},\mu_{H}]$; outside it the prior must be re-certified
  (Table~\ref{tab:friction}). Real-world validation currently includes a
  $90^{\circ}$ demonstration on one platform, residual
  simulation-to-reality mismatch persists after Phase~$\mathcal{E}_{5}$, the
  professional prior still depends on coach-authored instructions and LLM
  compilation rather than bands learned from demonstrations, curriculum progress
  can stall for long stretches (Fig.~\ref{fig:learning}). we lack a published
  matched baseline for quantitative comparison. Future work will close the
  remaining simulation-to-reality gap, learn bands from coach demonstrations,
  certify policies under broader conditions, and extend the framework toward
  emergency maneuvers beyond drift-parks.


  \section{Conclusion}
  \label{sec:conclusion}
  We presented \emph{proLearner}, a SAC framework that learned stunt
  maneuvers inside coach-restricted action bands and chains independently
  specified phases by model transfer. Safety and sample-efficiency guarantees
  followed from the WC-safe professional prior. On $90^{\circ}$ and $180^{\circ}$ drift-parks in simulation and on a real vehicle, held-out
  $90^{\circ}$ parks reached $100\%$ success on $50$ trials at nominal friction,
  clean $180^{\circ}$ parks reached about $83\%$ across the friction sweep, and
  training reached about $92\%$ success with $0.28$~m / $2.2^{\circ}$ mean
  terminal error in a $5.5$~m slot. Restricting the actor to the professional
  band is required for these parks; unconstrained SAC at the handling limit does
  not produce a reliable result.



  \balance
  \input{main.bbl}

\end{document}